\PassOptionsToPackage{pagebackref}{hyperref}
\documentclass[cameraready,twocolumn]{template/mac_automl_xmu_blue}
\RequireXeTeX

\makeatletter
\def\input@path{{content/}}
\makeatother
\graphicspath{{content/}}
\usepackage{fix-cm}
\usepackage{tabularx}
\usepackage{float}
\definecolor{oursbg}{RGB}{232,240,250}
\definecolor{deltagreen}{RGB}{30,130,76}

\newcommand{\method}{FRESH}

\DeclareCaptionFont{papercaption}{\fontencoding{OT1}\fontfamily{ptm}\selectfont}
\AtBeginDocument{\setlength{\parskip}{0pt}\setlength{\parindent}{1em}}
\setlist{itemsep=0pt,topsep=3pt,parsep=0pt,partopsep=0pt,leftmargin=*}

\titlespacing*{\section}{0pt}{10pt plus2pt minus2pt}{7pt}
\titlespacing*{\subsection}{0pt}{8pt plus2pt minus2pt}{5pt}
\titleformat{\paragraph}[runin]{\normalfont\normalsize\bfseries}{}{0pt}{}
\titlespacing*{\paragraph}{0pt}{3.25ex plus1ex minus0.2ex}{1em}
\crefname{figure}{Fig.}{Figs.}
\Crefname{figure}{Figure}{Figures}
\crefname{table}{Tab.}{Tabs.}
\Crefname{table}{Table}{Tables}
\crefname{section}{Sec.}{Secs.}
\Crefname{section}{Section}{Sections}
\crefname{algorithm}{Algorithm}{Algorithms}
\Crefname{algorithm}{Algorithm}{Algorithms}
\fancypagestyle{firststyle}{%
  \fancyhf{}
  \fancyhead[L]{\firstpageheaderlogos}
  \fancyfoot[C]{\sffamily\fontsize{8.6}{10}\selectfont\thepage}
}

\renewcommand{\authorrow}[1]{\makebox[\linewidth][c]{#1}\par\vspace{1.2pt}}
\makeatletter
\renewcommand{\@toptitlebar}{%
  {\color{omniaccent!88!black}\hrule height 2.4pt}
  \vskip 1.25mm
}
\renewcommand{\@bottomtitlebar}{%
  \vskip 1.25mm
  {\color{omniaccent!88!black}\hrule height 2.4pt}
}
\patchcmd{\mymaketitle}{\vskip 4.0mm}{\vskip 1.25mm}{}{\PackageError{FRESH}{Title spacing patch failed}{}}
\patchcmd{\mymaketitle}{\authorlist \vskip 2.4mm}{\authorlist \vskip 0.6mm}{}{\PackageError{FRESH}{Author spacing patch failed}{}}
\patchcmd{\mymaketitle}{\vskip 2.6mm}{\vskip 0.6mm}{}{\PackageError{FRESH}{Abstract spacing patch failed}{}}
\patchcmd{\mymaketitle}{top=4.1mm}{top=3.1mm}{}{\PackageError{FRESH}{Abstract top padding patch failed}{}}
\patchcmd{\mymaketitle}{bottom=4.2mm}{bottom=3.2mm}{}{\PackageError{FRESH}{Abstract bottom padding patch failed}{}}
\patchcmd{\mymaketitle}{\vskip 1.8mm}{\vskip 0.6mm}{}{\PackageError{FRESH}{Abstract heading spacing patch failed}{}}
\apptocmd{\mymaketitle}{%
  \vspace{0pt}
  \begingroup
  \centering
  \includegraphics[width=\linewidth]{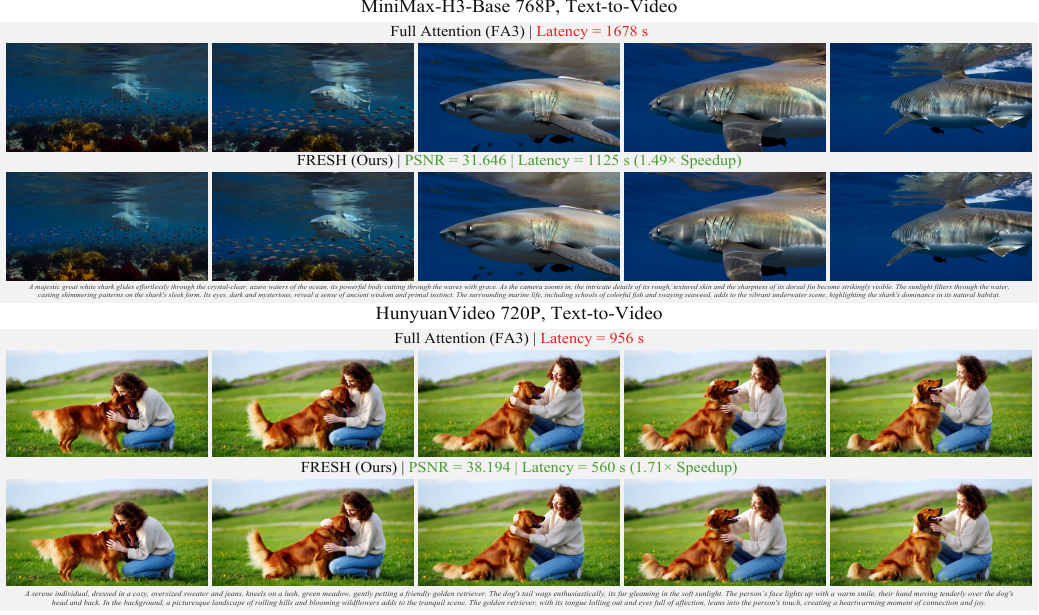}\par
  \fontencoding{OT1}\fontfamily{ptm}\selectfont
  \captionsetup{type=figure,hypcap=false,font=small,labelfont=papercaption,textfont=papercaption,labelsep=period,justification=justified,singlelinecheck=true}
  \caption{Qualitative comparisons on MiniMax-H3-Base and HunyuanVideo.
  Latency measures DiT denoising on a single H200 GPU with FA3; PSNR is averaged
  over all frames of each example video, using full attention as the reference.}
  \label{fig:teaser}
  \endgroup
}{}{\PackageError{FRESH}{Unable to attach teaser to native title block}{}}
\makeatother
\crefname{equation}{Eq.}{Eqs.}
\Crefname{equation}{Equation}{Equations}

\newcommand{\paperbodylayout}{%
  \fontencoding{OT1}\fontfamily{ptm}\selectfont
  \def\encodingdefault{OT1}%
  \renewcommand{\rmdefault}{ptm}%
  \captionsetup{font=small,labelfont=normalfont,textfont=normalfont,labelsep=period,justification=justified,singlelinecheck=true}
  \captionsetup[figure]{skip=10pt,justification=justified,singlelinecheck=true}
  \captionsetup[table]{skip=10pt}
  \setlength{\parindent}{1pc}%
  \setlist[itemize]{noitemsep,leftmargin=*,topsep=0em}%
  \setlist[enumerate]{noitemsep,leftmargin=*,topsep=0em}%
  \papersectioncommands
  \setlength{\textfloatsep}{20pt plus2pt minus4pt}%
  \setlength{\dbltextfloatsep}{20pt plus2pt minus4pt}%
  \setlength{\floatsep}{12pt plus2pt minus2pt}%
  \setlength{\dblfloatsep}{12pt plus2pt minus2pt}%
  \setlength{\intextsep}{12pt plus2pt minus2pt}%
}

\makeatletter
\font\paperelvbf=ptmb scaled 1100
\newcommand{\papersectioncommands}{%
  \def\papersection{\@startsection{section}{1}{\z@}{-10pt plus -2pt minus -2pt}{7pt}{\normalfont\large\bfseries\color{omniaccent}}}%
  \def\paperssect##1{\papersection*{##1}}%
  \def\papersect##1{\papersection{\texorpdfstring{\hskip -1em.~}{}##1}}%
  \def\section{\@ifstar\paperssect\papersect}%
  \def\papersubsection{\@startsection{subsection}{2}{\z@}{-8pt plus -2pt minus -2pt}{5pt}{\paperelvbf\color{omniaccent}}}%
  \def\paperssubsect##1{\papersubsection*{##1}}%
  \def\papersubsect##1{\papersubsection{\texorpdfstring{\hskip -1em.~}{}##1}}%
  \def\subsection{\@ifstar\paperssubsect\papersubsect}%
  \renewcommand{\paragraph}{\@startsection{paragraph}{4}{\z@}{3.25ex plus 1ex minus .2ex}{-1em}{\normalfont\normalsize\bfseries}}%
}
\makeatother

\setleftheadercontent{%
  \headerlogospace{1.6mm}%
  \headerlogo[-0.08\height]{10mm}{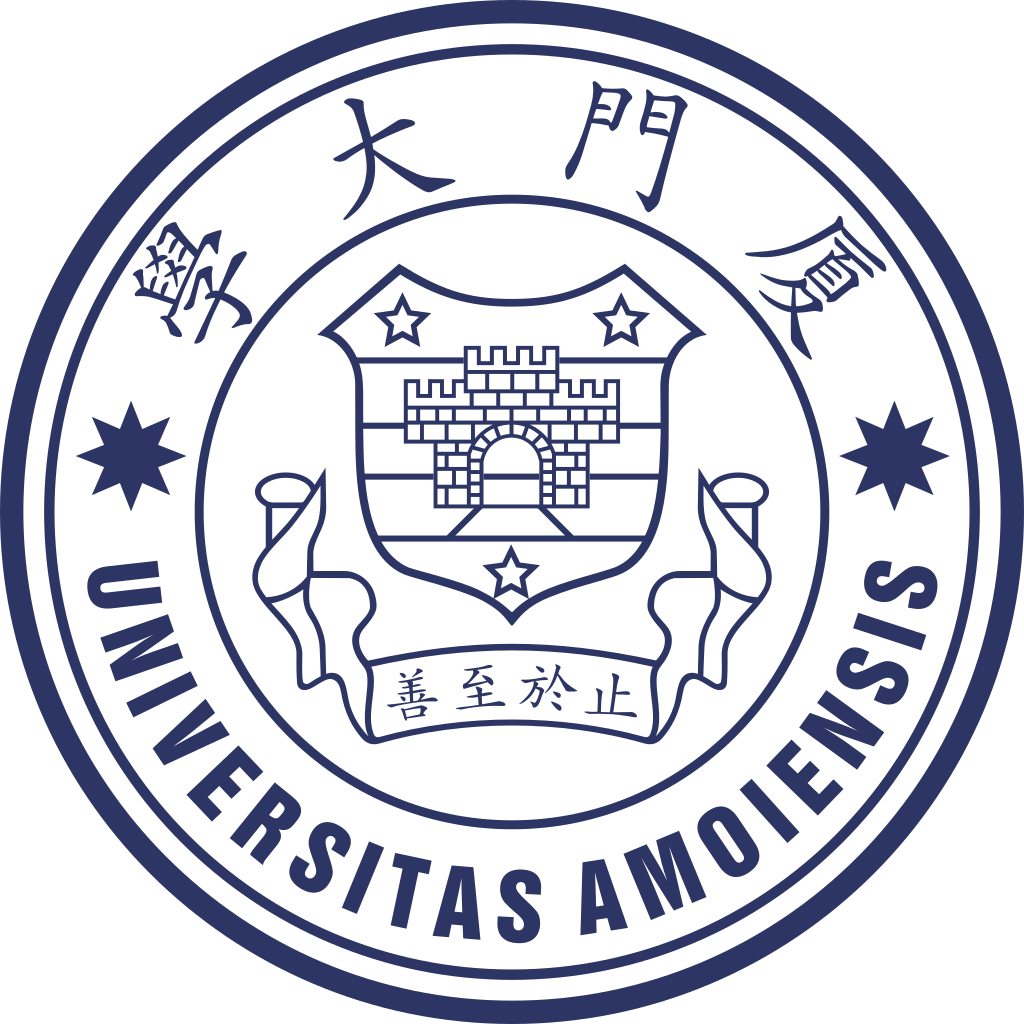}%
  \headerlogospace{2.8mm}%
  \headerlogo[-0.05\height]{9mm}{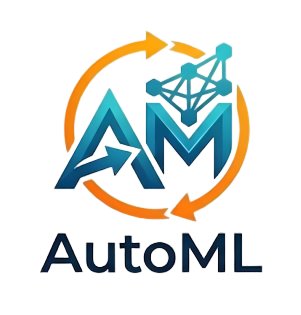}%
}
\setrightheadericon{}
\setrunningheadericon{%
  \headerlogospace{1.2mm}%
  \headerlogo[-0.03\height]{6.5mm}{assets/branding/automl.png}%
}
\setheadergroupname{MAC-AutoML}

\title{\method: Keeping Residual Caches Fresh to Track Full Attention in Sparse Diffusion Transformers}
\setfrontauthors{%
  {\fontsize{9.3}{11.2}\selectfont
  \authorrow{\authorentry{Chengwu Long}{1}, \authorentry{Lichen Ma}{2,3}, \authorentry{Yu He}{3}, \authorentry{Wenxiao Fan}{4}, \authorentry{Luohang Liu}{3}, \authorentry{Xiaoan Liu}{5}, \authorentry{Yuexiao Ma}{6}, \authorentry{Jinsen Su}{1}}%
  \authorrow{\authorentry{Yu Guo}{2}, \authorentry{Fei Wang}{2}, \authorentry{Jinbao Xue}{3}, \authorentry{Xiawu Zheng}{1}, \authorentry{Ke Zhang}{3}, \authorentry{Junshi Huang}{3}, \authorentry{Rongrong Ji}{1}}%
  }
}
\setfrontaffiliations{%
  {\sffamily\fontsize{8.8}{10.6}\selectfont
  \affiliationline{\authormark{1}Xiamen University\quad \authormark{2}Xi'an Jiaotong University\quad \authormark{3}JD.com}
  \affiliationline{\authormark{4}Beijing Institute of Technology\quad \authormark{5}Wuhan University\quad \authormark{6}Nanyang Technological University}
  }
}
\setfrontcontact{%
  \contactline{\sffamily\fontsize{8}{9.4}\selectfont\href{mailto:longchengwu@stu.xmu.edu.cn}{longchengwu@stu.xmu.edu.cn}}
}
\usecustomauthorlayout
\patchcmd{\affiliationlist}{\vspace{2.8mm}}{}{}{\PackageError{FRESH}{Affiliation spacing patch failed}{}}
\abstract{Attention consumes the majority of the computational time in video DiT.
Sparse attention can reduce this cost while discarding the collective contribution of unselected tokens, and thus inevitably degrades the generation quality.
Residual reuse recovers this contribution by caching the difference between the outputs of full and sparse attention at the refresh step and adding it back at subsequent reuse steps.
We point out that, with residual reuse, the difference between the recovered output and the full attention output at the reuse step equals the difference between the cached residual and the current residual.
We observe that refresh requirements vary across attention heads and prompts, and that shrinking the cached residual reduces reuse error.
These observations motivate \method{}, which improves residual reuse in two complementary dimensions: adaptively allocating a limited refresh budget and shrinking the residual to be reused.
Head-wise Refresh estimates each head's reuse error using a small set of probe queries and allocates a shared refresh budget online according to these errors.
Residual Shrinking uses current cluster means to estimate the unselected tokens' contribution at every step and caches the remaining residual to reduce reuse error.
On Wan2.1, HunyuanVideo, and MiniMax-H3, \method{} improves PSNR over MC-Sparse by 1.02--2.41\,dB while achieving 1.47$\times$--1.71$\times$ denoising speedups over full attention.
}

\begin{document}
\flushbottom
\onecolumn
\begingroup
\setlength{\topsep}{3pt}
\setlength{\partopsep}{0pt}
\mymaketitle
\endgroup
\twocolumn
\paperbodylayout

\section{Introduction}
\label{sec:intro}

Diffusion Transformers (DiTs)~\cite{peebles2023dit} have become the core
architecture for high-fidelity video generation~\cite{wan2025wan,
kong2025hunyuanvideo,minimax2026h3}. A video DiT processes tens of thousands
of spatiotemporal tokens at every denoising step, and the quadratic cost of
attention dominates its inference latency. Sparse attention reduces this cost
by evaluating only a subset of query--key interactions~\cite{xi2025svg,yang2026svg2,zhang2025spargeattn}. The
unselected tokens form a long tail that is dropped, yet together they still
carry a substantial share of the attention, and generation quality degrades
as sparsity increases~\cite{chen2026mcsparse,zhou2026svgear,zhang2025sla}.

An effective way to recover the contribution lost through sparsification
is residual reuse: evaluating full attention at a few refresh steps, caching
the difference between full and sparse attention outputs, and reusing it
across subsequent denoising steps, exploiting its temporal
stability~\cite{yuan2024ditfastattn,chen2026mcsparse}. After reuse,
the gap between sparse and full attention reduces to the difference between
the current and cached residuals, which we call the reuse error. We call a residual cache
\emph{fresh} when this error remains below a threshold. Our goal is to
minimize this reuse error under a limited refresh budget, so that sparse
attention closely tracks full attention.

\begin{figure}[!htbp]
  \centering
  \includegraphics[width=\linewidth]{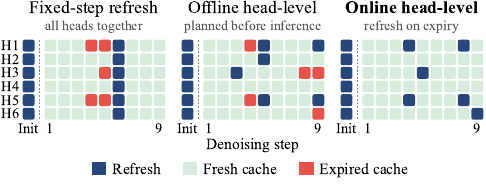}
  \caption{Illustration of refresh positions across heads. \method{} refreshes each head right before its cache
  expires and keeps caches fresh with the same number of refreshes.
  Fixed-step refresh and offline head-level refresh leave caches expired between
  refreshes.}
  \label{fig:refresh-compare}
\end{figure}

Existing methods determine their refresh schedules before inference
(\cref{fig:refresh-compare}). MC-Sparse refreshes all heads together at preset
steps~\cite{chen2026mcsparse}, while DiTFastAttn decides
offline on calibration prompts when each layer reuses cached
results~\cite{yuan2024ditfastattn}. However, residual reuse error evolves differently
across heads, leading to distinct refresh requirements that schedules fixed
before inference fail to accommodate.

Moreover, the reuse error of the same head also varies across prompts. A
head's cache that remains fresh for many steps on one prompt may expire within
only a few steps on another. Therefore, refresh schedules derived from
calibration prompts are difficult to apply to new prompts.

Besides refresh timing, cache contents also affect residual reuse error. We
observe that smaller cached residuals change less between adjacent steps.
Part of the unselected tokens' contribution can be estimated at low cost at
every step using current group-level statistics~\cite{li2026pisa,zhou2026svgear,li2026solattn}.
After subtracting this estimate, the remaining residual is smaller and
changes less across steps, reducing the error each reuse introduces.

Based on these observations, we propose \method{}, which improves sparse
attention through more accurate residual reuse by shrinking the residual and
adapting refresh timing. \emph{Head-wise Refresh} makes online, head-wise
refresh decisions by estimating each head's current reuse error during
inference and allocating a shared refresh budget to heads whose caches have
expired. \emph{Residual Shrinking} estimates part of the unselected tokens'
contribution at every step using current cluster means and caches only the
remaining residual. Together, the two components keep residual caches fresh
through timely refreshes and a smaller residual.

Our contributions are summarized below.
\begin{itemize}
  \item We revisit sparse attention through residual reuse and empirically
  identify residual shrinking and adaptive refresh timing as two complementary
  directions for improving its accuracy.
  \item We propose \method{}, which combines online Head-wise Refresh with
  Residual Shrinking based on mean compensation tailored to token-level
  selection, reducing reuse error through adaptive refresh timing and a
  smaller cached residual.
  \item On Wan2.1, HunyuanVideo, and MiniMax-H3, FRESH brings outputs closer 
  to full attention than MC-Sparse while achieving higher DiT denoising speedups.
\end{itemize}

\begin{figure*}[t]
  \centering
  \includegraphics[width=0.98\textwidth]{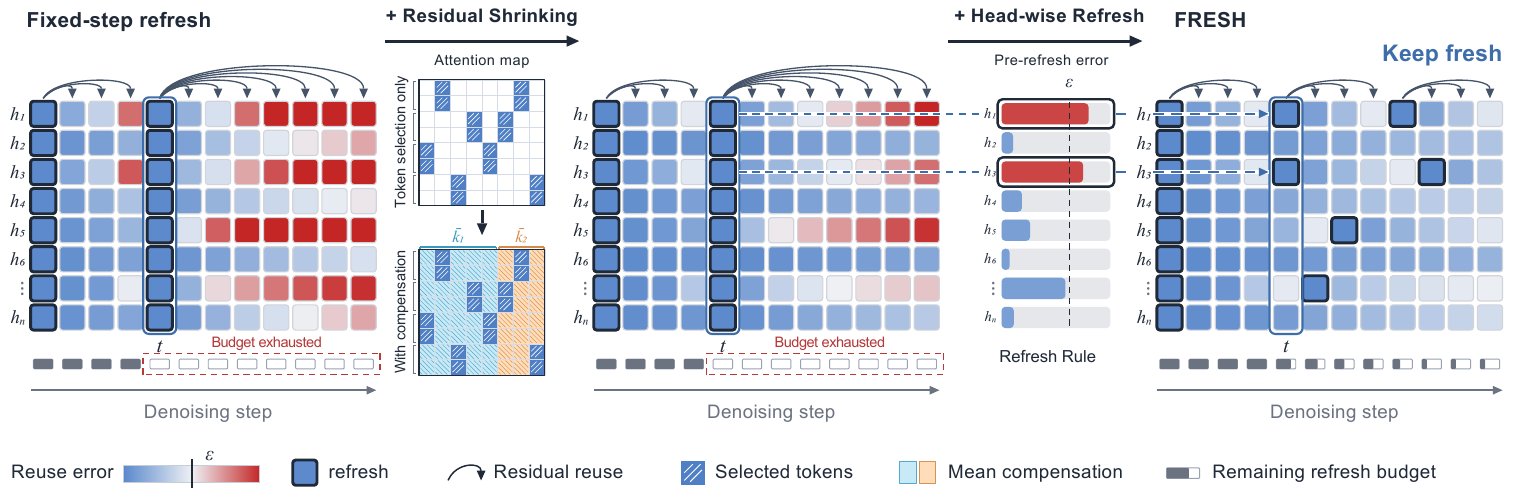}
  \caption{Overview of \method{}. From left to right: MC-Sparse refreshes all
  heads together at fixed steps; Residual Shrinking caches a smaller residual
  after mean compensation using current cluster means, so the reuse error remains consistently lower; 
  Head-wise Refresh refreshes each head when its cache expires,
  keeping caches fresh within the same refresh budget.}
  \label{fig:overview}
\end{figure*}

\section{Related Work}
\label{sec:related}

\paragraph{Sparse attention.}
Attention weights in video DiTs concentrate on a small number of tokens~\cite{wu2025vmoba,zhang2025vsa,zhang2026spargeattn2,liang2026vmonarch,zhang2025sla,zhang2026sla2},
motivating sparse attention that focuses computation primarily on important
key--value tokens. Existing methods mainly improve important-token
identification through structured spatiotemporal or multimodal
patterns~\cite{xi2025svg,li2025radial,zhang2025sta,yuan2024ditfastattn,zhang2025ditfastattnv2},
online block selection using estimated attention
scores~\cite{xia2025adaspa,xu2025xattention,zhang2025spargeattn,chen2025rainfusion2,liu2026moddit},
clustering that concentrates important interactions into contiguous
blocks~\cite{yang2026svg2,tan2026adacluster,luo2026svoo}, and more accurate
token-level KV selection~\cite{chen2026mcsparse}. However, unselected tokens
collectively retain substantial attention mass, and discarding them introduces
errors that grow with sparsity~\cite{chen2026mcsparse,li2026pisa,zhou2026svgear}.
PISA and SVG-EAR compensate for discarded
contributions using block-level mean statistics~\cite{li2026pisa,zhou2026svgear}. This compensation suits
coarse block-level selection but does not directly accommodate fine-grained
token-level selection, where selected tokens cut irregularly across block
boundaries~\cite{chen2026mcsparse}.

\paragraph{Residual reuse.}
The residual between full and sparse attention outputs captures the
approximation error introduced by sparsification and remains relatively stable
across adjacent denoising steps~\cite{yuan2024ditfastattn,chen2026mcsparse}.
Residual reuse exploits this property by caching the residual at refresh steps
and adding it back to the sparse output at subsequent steps. However, as the
interval since the last refresh increases, the residual required at the current
step deviates further from the cached value, requiring periodic full-attention
refreshes. Each refresh incurs the cost of full attention, so the refresh
schedule trades accuracy against computational cost.
DiTFastAttn~\cite{yuan2024ditfastattn} searches layer-level compression plans
offline on calibration prompts to determine when cached results are reused,
while MC-Sparse~\cite{chen2026mcsparse} refreshes all heads together at preset
steps. These schedules are fixed before inference and shared across prompts,
limiting their ability to adapt to differences in dynamics across heads
and prompts.

\paragraph{Feature caching.}
Feature caching reuses features from earlier denoising steps to skip all or
part of the network computation at selected steps~\cite{lv2024fastercache,ma2024deepcache,ma2025magcache,wang2026elasticdit,wang2026precisecache,zou2025toca}.
Reuse schedules can be fixed in advance~\cite{gao2025lemica,lv2024fastercache,ma2024deepcache,liu2025taylorseer}
or determined online from signals such as timestep-modulated inputs,
shallow-layer feature changes, or spectral evolution~\cite{bu2025dicache,liu2026seacache,kahatapitiya2025adacache,liu2025teacache,navicache2026,zhou2025easycache}.
In contrast, residual reuse skips no network module. The cached residual is
only added to the sparse attention output to compensate for the unselected
tokens. The two are therefore orthogonal.

\section{Method}
\label{sec:method}

We first formulate the residual reuse problem and present the overall
design of \method{} in \cref{sec:framework}. We then detail its two
components: Head-wise Refresh in \cref{sec:refresh} and Residual
Shrinking in \cref{sec:compensation}.

\subsection{\method{}: Tracking Full Attention}
\label{sec:framework}

Consider one attention head at denoising step $t$, and denote its full
attention output by $O_t^{\mathrm{full}}$. A sparse attention method
partitions the queries into groups, selects for each group $g$ a set $S_g$ of
key--value (KV) tokens shared by its queries, and evaluates attention over
$S_g$ only, giving $O_t^{\mathrm{sp}}$. \method{} computes the selected tokens
exactly with the sparse attention kernel of MC-Sparse~\cite{chen2026mcsparse}.

Let $R_t=O_t^{\mathrm{full}}-O_t^{\mathrm{sp}}$ denote the residual at step
$t$. Residual reuse evaluates full attention at the last refresh step $\tau$
of the current head and caches
$R_\tau=O_\tau^{\mathrm{full}}-O_\tau^{\mathrm{sp}}$. At every later step $t$
until the next refresh, it adds $R_\tau$ to the sparse output, giving
$O_t^{\mathrm{sp}}+R_\tau$. The error of this output is
\begin{equation}
  (O_t^{\mathrm{sp}}+R_\tau)-O_t^{\mathrm{full}}=R_\tau-R_t.
  \label{eq:reuse-error}
\end{equation}

By \cref{eq:reuse-error}, the output error after residual reuse equals the
difference between the cached and current residuals, which we call the reuse
error. \method{} aims to reduce the reuse error through two complementary
components. Residual Shrinking (\cref{sec:compensation}) reduces cross-step
differences by shrinking the residual to be reused. Head-wise Refresh
(\cref{sec:refresh}) allocates the refresh budget online according to each
head's reuse error to keep residual caches fresh.

Specifically, Residual Shrinking builds a mean compensation term $M_t$ from
current cluster statistics and subtracts it from $R_t$ to obtain the
remaining residual $\tilde R_t$. The remaining residual and the reuse
prediction are
\begin{equation}
  \begin{gathered}
    \tilde R_t=R_t-M_t=O_t^{\mathrm{full}}-O_t^{\mathrm{sp}}-M_t,\\
    \widehat O_t=O_t^{\mathrm{sp}}+M_t+\tilde R_{\tau},
  \end{gathered}
  \label{eq:hybrid-output}
\end{equation}
Here, $\tilde R_\tau=R_\tau-M_\tau$ is cached at the last refresh step
$\tau$ for reuse at subsequent steps. The reuse error then becomes
\begin{equation}
  \widehat O_t-O_t^{\mathrm{full}}=\tilde R_{\tau}-\tilde R_t.
  \label{eq:shrunk-reuse-error}
\end{equation}

The remaining residual is smaller than the plain residual and changes less
across steps, so the reuse error remains consistently lower.

However, the further a step is from the last refresh, the more the residual
it requires deviates from the cached one, so the cache still needs to be
refreshed with full attention. We measure the reuse error per head by the
relative squared error (RSE)
\begin{equation}
  e_t=\frac{\|\tilde R_{\tau}-\tilde R_t\|_F^2}
           {\|O_t^{\mathrm{full}}\|_F^2},
  \label{eq:rse}
\end{equation}
and say that a cache expires once $e_t$ exceeds a threshold $\epsilon$.
Head-wise Refresh estimates each head's reuse error online and updates
expired caches within a shared refresh budget.

At each step, a refreshed head outputs full attention and caches the current
$\tilde R_t$, and every other head outputs the reuse prediction in
\cref{eq:hybrid-output}. The full procedure is illustrated in
\cref{fig:overview} and summarized in \cref{alg:fresh}.

\subsection{Head-wise Refresh}
\label{sec:refresh}

Intuitively, attention heads take on different roles in generating a video,
such as static backgrounds or moving subjects, and thus change at different
paces during denoising. The role of a head also depends on what the prompt
describes. Each cache may therefore expire at a different step, which only
inference reveals. The following two observations confirm both points.

\begin{figure}[t]
  \centering
  \includegraphics[width=\linewidth]{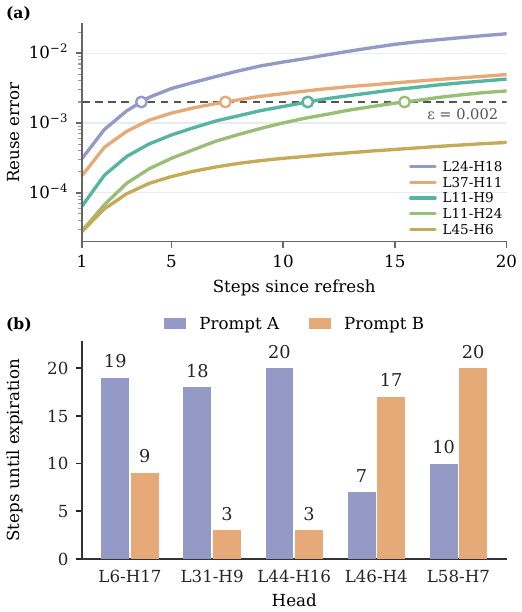}
  \caption{Cache expiration of heads on HunyuanVideo. (a) Reuse error
  after cache initialization. (b) Steps until expiration under different
  prompts.}
  \label{fig:expire}
\end{figure}

\paragraph{Observation 1.}
\emph{Caches expire at different steps across heads.}
\Cref{fig:expire}(a) follows the reuse error of heads after cache
initialization, with open circles marking where each cache expires. Under
the same threshold, some caches expire within a few steps, while others
remain fresh for many steps. Fixed-step
refresh~\cite{chen2026mcsparse} updates all heads together at preset steps,
so any shared step comes too late for some heads and too early for others.
Refresh should therefore be decided for each head separately.

\paragraph{Observation 2.}
\emph{The same head's cache expires at different steps across prompts.}
\Cref{fig:expire}(b) compares, under different prompts, the number of steps
from cache initialization until each cache expires. A head's cache that stays
fresh for many steps under one prompt can expire within a few steps under
another, and vice versa. A plan fixed offline on calibration
prompts~\cite{yuan2024ditfastattn} therefore
refreshes the wrong heads on new prompts, and refresh
should be decided online during inference.

Based on these two observations, Head-wise Refresh decides for every head
online during inference whether its cache has expired, and spends a shared
refresh budget on heads with expired caches.

\paragraph{Estimating the current error.}
Head-wise Refresh must decide at every step whether each head's cache has
expired by checking whether $e_t$ in \cref{eq:rse} exceeds $\epsilon$.
Computing \cref{eq:rse} exactly, however, requires the head's full attention
output over all queries, which amounts to evaluating full attention at every
step and cancels the speedup of sparse attention. We therefore estimate
$e_t$ on a small set of queries. Each head uses $p=512$ evenly spaced probe
queries $P$. For these queries, it computes two outputs: the current full
attention output $O_{t,P}^{\mathrm{full}}$, and the output $\widehat O_{t,P}$
obtained by reusing the cached residual according to \cref{eq:hybrid-output}. Restricting
\cref{eq:rse} to the probe rows and using \cref{eq:shrunk-reuse-error},
the reuse error is estimated as
\begin{equation}
  \widehat e_t=\frac{\|\tilde R_{\tau,P}-\tilde R_{t,P}\|_F^2}
           {\|O^{\mathrm{full}}_{t,P}\|_F^2}
  =\frac{\|\widehat O_{t,P}-O^{\mathrm{full}}_{t,P}\|_F^2}
           {\|O^{\mathrm{full}}_{t,P}\|_F^2},
  \label{eq:probe-rse}
\end{equation}
where the subscript $P$ takes the probe rows. This estimate serves directly
as the criterion of the refresh rule below. Since $p$ is far smaller than
the number of queries, the estimate is cheap.
\Cref{sec:probe-accuracy} validates the estimate by comparing the refresh
decisions it yields with those from the full-query RSE.

\paragraph{Refresh rule.}
Full attention evaluations are limited by a budget of head refreshes, shared
by all heads in all sparse layers over the whole denoising process. Refresh
decisions are made online, so future reuse errors are unknown at decision
time. Moreover, an error introduced at an early step propagates through
subsequent denoising steps and accumulates along the trajectory, so at the
same reuse error, an expired cache costs more early than late. Head-wise
Refresh therefore adopts a greedy strategy that refreshes a head as soon as
its cache expires. Writing $\widehat e_{t,h}$ for the probe estimate of head $h$, the
heads to refresh are the expired ones,
\begin{equation}
  \mathcal U_t=\{h:\widehat e_{t,h}>\epsilon\}.
  \label{eq:refresh-rule}
\end{equation}

Each head in $\mathcal U_t$ outputs full attention and caches a new
residual, while the other heads output their reuse prediction.

\subsection{Residual Shrinking}
\label{sec:compensation}

\begin{figure}[!htb]
  \centering
  \includegraphics[width=\linewidth]{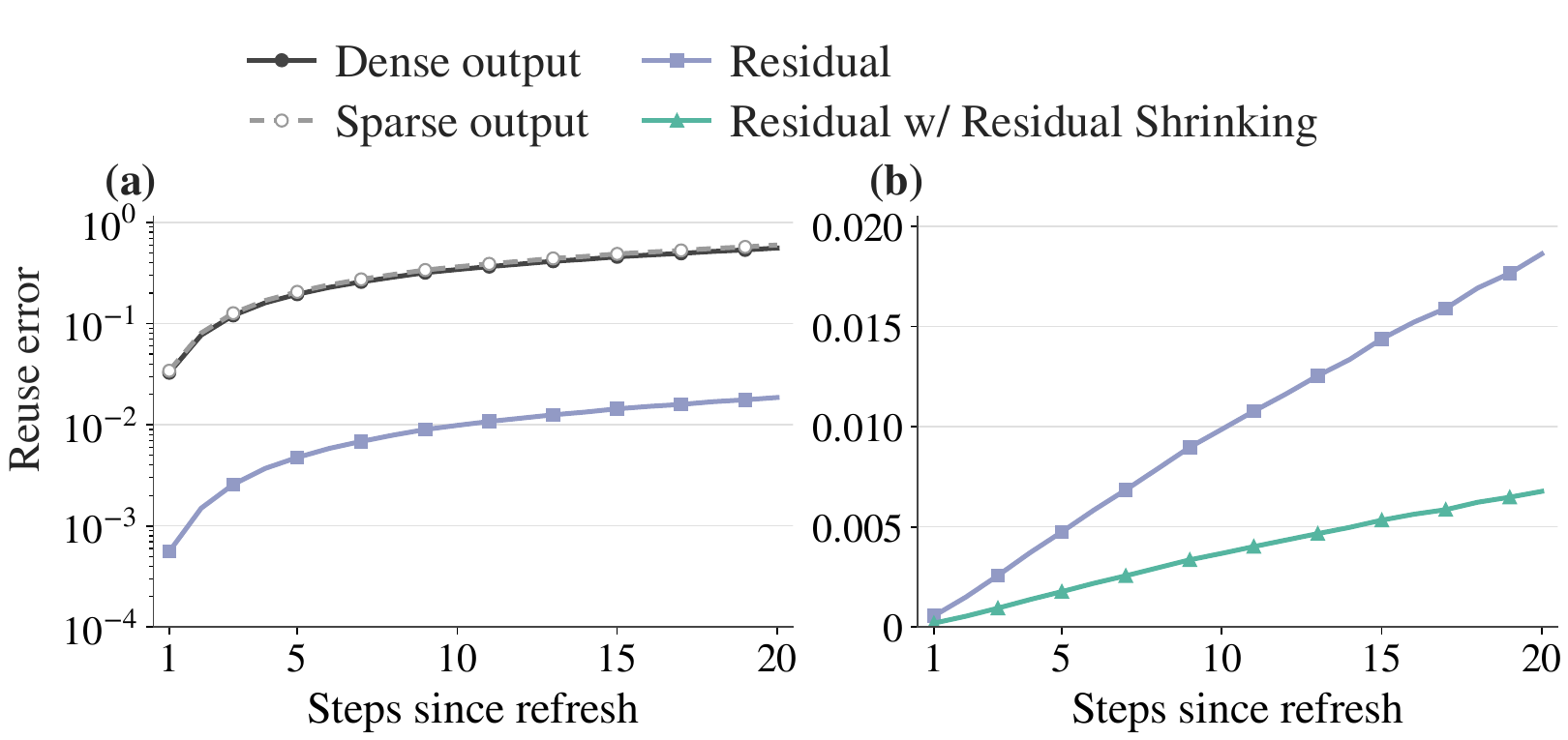}
  \caption{Reuse error of each cached quantity on HunyuanVideo.}
  \label{fig:drift}
\end{figure}

\paragraph{Observation 3.}
\emph{A smaller cached quantity gives a smaller reuse error.}
As shown in \cref{fig:drift}(a), we cache each quantity at a refresh step and
compare the cached value with its ground truth recomputed at subsequent
steps, showing how its reuse error changes with the number of steps since
refresh. Reusing the
dense or sparse output gives a large error, whereas reusing the residual
between them gives a much smaller one. This suggests that a smaller cached
quantity may give a smaller reuse error. We therefore shrink the residual
further by constructing the mean compensation term $M_t$ in Eq.~(2) from cluster
statistics and caching only the remaining
difference. As shown in \cref{fig:drift}(b), this indeed consistently lowers
the reuse error and slows its growth over subsequent steps.

\begin{algorithm}[!t]
  \caption{\method{}}
  \label{alg:fresh}
  \begin{algorithmic}[1]
    \Require Step $t$, current $Q,K,V$, cached $\tilde R$ per head,
      previous cluster means, remaining refresh budget $b$
    \Ensure Attention output $\widehat O_t$, updated caches and budget
    \State Update current key clusters and K/V means
    \State $\mathcal U\gets\varnothing$ \Comment{heads to refresh}
    \If{cache initialization}
      \State $\mathcal U\gets$ all heads in this layer
    \ElsIf{$b>0$}
      \State Compute $\widehat e_h$ by \cref{eq:probe-rse} on probe queries
      \State $\mathcal U\gets$ up to $b$ heads in $\{h:\widehat e_h>\epsilon\}$ with
        the largest $\widehat e_h$
    \EndIf
    \State $b\gets b-|\mathcal U|$
    \For{each head $h$ \textbf{in parallel}}
      \If{$h\in\mathcal U$}
        \State Compute $O^{\mathrm{full}}_{t,h}$
      \EndIf
      \State Compute $O^{\mathrm{sp}}_{t,h}$, and form $M_{t,h}$ by \cref{eq:combine}
      \If{$h\in\mathcal U$}
        \State $\tilde R_h\gets O^{\mathrm{full}}_{t,h}-O^{\mathrm{sp}}_{t,h}-M_{t,h}$
        \State $\widehat O_{t,h}\gets O^{\mathrm{full}}_{t,h}$
      \Else
        \State $\widehat O_{t,h}\gets O^{\mathrm{sp}}_{t,h}+M_{t,h}+\tilde R_h$
      \EndIf
    \EndFor
  \end{algorithmic}
\end{algorithm}

\paragraph{Shared means.}
We cluster the keys at every step with the method of
SVG2~\cite{yang2026svg2}, which gives each cluster $C_c$ its size $|C_c|$,
mean key $\bar k_c$, and mean value $\bar v_c$. For query group $g$, the
unselected tokens of cluster $c$ are $C_c\setminus S_g$, with exact means
\begin{equation}
  \bar k_{g,c}=\frac{1}{|C_c\setminus S_g|}\sum_{j\in C_c\setminus S_g}k_j,
  \label{eq:exact-mean}
\end{equation}
and $\bar v_{g,c}$ defined analogously.
Intuitively, the selected sets cut irregularly across
clusters~\cite{chen2026mcsparse}, so these means would differ across query
groups. Every pair of query group and cluster would then need its own mean,
which is costly to prepare at every step. However, we find that these exact means stay close to the full-cluster
means, with average cosine similarities of 99.6\% and 99.0\% to
$\bar k_c$ and $\bar v_c$, respectively. We can therefore share $\bar k_c$ and $\bar v_c$ across
groups and keep only the counts group-specific, which reduces the preparation
time of the means for each layer from 183.6\,ms to 1.1\,ms, a $167\times$ speedup.

\paragraph{Residual Shrinking.}
For query $i$ with head dimension $d$ in group $g$, we represent the
unselected tokens of cluster $c$ by shared means weighted by their number:
\begin{equation}
  w_{t,ic}=\big(|C_c|-|C_c\cap S_g|\big)
    \exp\!\big(q_{t,i}^{\top}\bar k_c/\sqrt d\big).
  \label{eq:weight}
\end{equation}
The scores $Q\bar K^{\top}$ are computed once for all queries, and each
query scales them by the counts of its own group, obtained by subtracting
the cluster labels of its selected tokens. Normalizing these weights jointly
with the exact sparse attention, whose partition function is $Z_{t,i}$,
gives the mean compensation term
\begin{equation}
  M_{t,i}=
  \frac{\sum_c w_{t,ic}\,(\bar v_c-O^{\mathrm{sp}}_{t,i})}
       {Z_{t,i}+\sum_c w_{t,ic}} .
  \label{eq:combine}
\end{equation}
This term completes the compensated reuse prediction in
\cref{eq:hybrid-output}. At a refresh, the head caches the remaining
residual $\tilde R_t$; between refreshes, its reuse error follows
\cref{eq:shrunk-reuse-error}.

\section{Experiments}
\label{sec:experiments}

\subsection{Experimental Setup}
\label{sec:setup}

\paragraph{Models and baselines.}
We evaluate on the video branch of MiniMax-H3-Base~\cite{minimax2026h3},
Wan2.1-14B-I2V/T2V~\cite{wan2025wan}, and
HunyuanVideo-13B~\cite{kong2025hunyuanvideo}. Following MC-Sparse~\cite{chen2026mcsparse},
we use 50 Penguin Benchmark prompts for text-to-video and 50 VBench~\cite{huang2024vbench}
image--prompt pairs for image-to-video. We compare with full attention using
FlashAttention-3 (FA3)~\cite{shah2024flashattention3} and with SVG2~\cite{yang2026svg2}, SVG-EAR~\cite{zhou2026svgear}, and
MC-Sparse, each rerun in its default configuration under our setup.

\paragraph{Metrics.}
PSNR, SSIM, and LPIPS~\cite{zhang2018lpips} measure fidelity to full-attention outputs, and VBench~\cite{huang2024vbench}
measures imaging quality (ImgQual) and background consistency (BgCons).
Efficiency is measured by DiT denoising speedup over FA3 full attention on an H200 GPU.
We also report density, the retained KV fraction within sparse attention.

\paragraph{Implementation.}
We implement \method{} on top of MC-Sparse, using its sparse attention kernel
with the same optimized operators, and follow its experimental settings.
All heads in the sparse layers initialize their caches at the last
full-attention warm-up step. For each model, we select the refresh threshold
$\epsilon$ and refresh budget on an independent calibration set of 10 prompts,
disjoint from the evaluation set, and keep them fixed throughout evaluation.
For MiniMax-H3, Wan2.1 I2V, Wan2.1 T2V, and HunyuanVideo, the average
refresh budget per head, including cache initialization, is 3/2/2/2, and
$\epsilon$ is 0.002/0.003/0.004/0.002. 
Across all models, Head-wise Refresh uses 512 probe queries per head, 
and Residual Shrinking uses 300 key clusters per head, with a 10-iteration k-means initialization 
and a two-iteration update at each subsequent step.

\subsection{Main Results}
\label{sec:quality}

As shown in \cref{tab:main}, across all evaluated models, \method{}
achieves the highest fidelity to full attention and the largest DiT denoising
speedup among the compared sparse attention methods. On HunyuanVideo,
\method{} reaches 38.827~dB PSNR with a 1.71$\times$ speedup, compared with
36.416~dB and 1.58$\times$ for MC-Sparse. On MiniMax-H3 and Wan2.1,
\method{} improves PSNR over MC-Sparse by 1.020--1.603~dB with speedups of
1.47$\times$--1.50$\times$, while maintaining VBench scores close to full
attention. The qualitative comparisons in \cref{fig:qualitative} show that
\method{} produces videos visually closer to full-attention outputs than
MC-Sparse, consistent with the fidelity metrics.

\begin{table*}[p]
  \centering
  \caption{Video generation results. PSNR, SSIM, and LPIPS compare with
  full-attention outputs; ImgQual and BgCons are VBench scores. Speedup
  measures DiT denoising only. Bold and underlined values
  indicate the best and second-best results, excluding Full Attn.}
  \label{tab:main}
  \setlength{\tabcolsep}{8pt}
  \renewcommand{\arraystretch}{1.12}
  \begin{tabularx}{\textwidth}{>{\raggedright\arraybackslash}X|ccccc|cc}
    \toprule
    \textbf{Method} & \textbf{PSNR}$\uparrow$ & \textbf{SSIM}$\uparrow$
      & \textbf{LPIPS}$\downarrow$ & \textbf{ImgQual}$\uparrow$
      & \textbf{BgCons}$\uparrow$ & \textbf{Density}
      & \textbf{Speedup}$\uparrow$ \\
    \midrule
    \multicolumn{8}{l}{\textbf{MiniMax-H3-Base, 768p, T2AV (video branch)}} \\
    \midrule
    Full Attn (FA3) & -- & -- & -- & 0.696 & 0.943 & 100\% & 1.00$\times$ \\
    SVG2 & 21.373 & 0.719 & 0.314 & 0.676 & 0.943 & 16.32\% & 1.38$\times$ \\
    SVG-EAR & 22.469 & 0.752 & 0.284 & 0.681 & \textbf{0.944} & 16.84\% & 1.31$\times$ \\
    MC-Sparse & \underline{29.009} & \underline{0.916} & \underline{0.155} & \textbf{0.697} & \underline{0.944} & 25.0\% & \underline{1.45$\times$} \\
    \rowcolor{oursbg}\method{} (Ours) & \textbf{30.612} & \textbf{0.936} & \textbf{0.144} & \underline{0.695} & 0.943 & 15.0\% & \textbf{1.49$\times$} \\
    \midrule
    \multicolumn{8}{l}{\textbf{Wan2.1-14B-I2V, 720p}} \\
    \midrule
    Full Attn (FA3) & -- & -- & -- & 0.689 & 0.959 & 100\% & 1.00$\times$ \\
    SVG2 & 25.832 & 0.842 & 0.214 & 0.684 & 0.952 & 28.25\% & 1.21$\times$ \\
    SVG-EAR & 29.794 & 0.918 & 0.155 & 0.688 & 0.958 & 24.49\% & 1.19$\times$ \\
    MC-Sparse & \underline{30.652} & \underline{0.927} & \underline{0.148} & \underline{0.688} & \textbf{0.959} & 25.0\% & \underline{1.41$\times$} \\
    \rowcolor{oursbg}\method{} (Ours) & \textbf{31.722} & \textbf{0.939} & \textbf{0.141} & \textbf{0.688} & \underline{0.958} & 15.0\% & \textbf{1.47$\times$} \\
    \midrule
    \multicolumn{8}{l}{\textbf{Wan2.1-14B-T2V, 720p}} \\
    \midrule
    Full Attn (FA3) & -- & -- & -- & 0.677 & 0.965 & 100\% & 1.00$\times$ \\
    SVG2 & 23.668 & 0.827 & 0.225 & 0.665 & 0.960 & 29.37\% & 1.20$\times$ \\
    SVG-EAR & 26.247 & 0.884 & 0.172 & 0.675 & 0.964 & 25.13\% & 1.19$\times$ \\
    MC-Sparse & \underline{26.838} & \underline{0.894} & \underline{0.162} & \textbf{0.679} & \underline{0.965} & 25.0\% & \underline{1.42$\times$} \\
    \rowcolor{oursbg}\method{} (Ours) & \textbf{27.858} & \textbf{0.906} & \textbf{0.154} & \underline{0.678} & \textbf{0.966} & 15.0\% & \textbf{1.50$\times$} \\
    \midrule
    \multicolumn{8}{l}{\textbf{HunyuanVideo-13B-T2V, 720p}} \\
    \midrule
    Full Attn (FA3) & -- & -- & -- & 0.682 & 0.952 & 100\% & 1.00$\times$ \\
    SVG2 & 26.821 & 0.867 & 0.239 & 0.640 & 0.944 & 24.13\% & 1.36$\times$ \\
    SVG-EAR & 31.875 & 0.950 & 0.136 & 0.679 & 0.949 & 22.37\% & 1.33$\times$ \\
    MC-Sparse & \underline{36.416} & \underline{0.979} & \underline{0.110} & \textbf{0.683} & \underline{0.952} & 25.0\% & \underline{1.58$\times$} \\
    \rowcolor{oursbg}\method{} (Ours) & \textbf{38.827} & \textbf{0.985} & \textbf{0.103} & \underline{0.682} & \textbf{0.953} & 15.0\% & \textbf{1.71$\times$} \\
    \bottomrule
  \end{tabularx}

  \vspace{12pt}
  \begingroup
  \includegraphics[width=\textwidth]{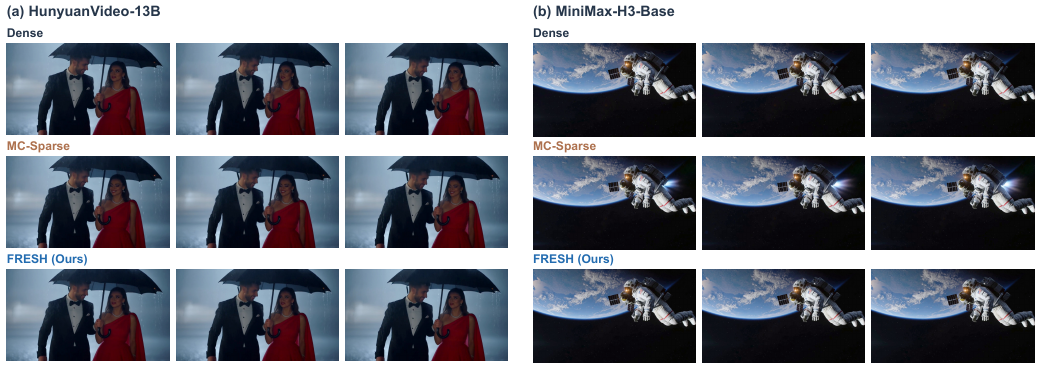}
  \captionof{figure}{Video generation samples of different attention mechanisms,
  including dense attention, MC-Sparse (density=25\%), and \method{} (density=15\%).}
  \label{fig:qualitative}
  \endgroup
\end{table*}

\subsection{Probe Accuracy}
\label{sec:probe-accuracy}

\begin{figure}[H]
  \centering
  \includegraphics[width=\linewidth]{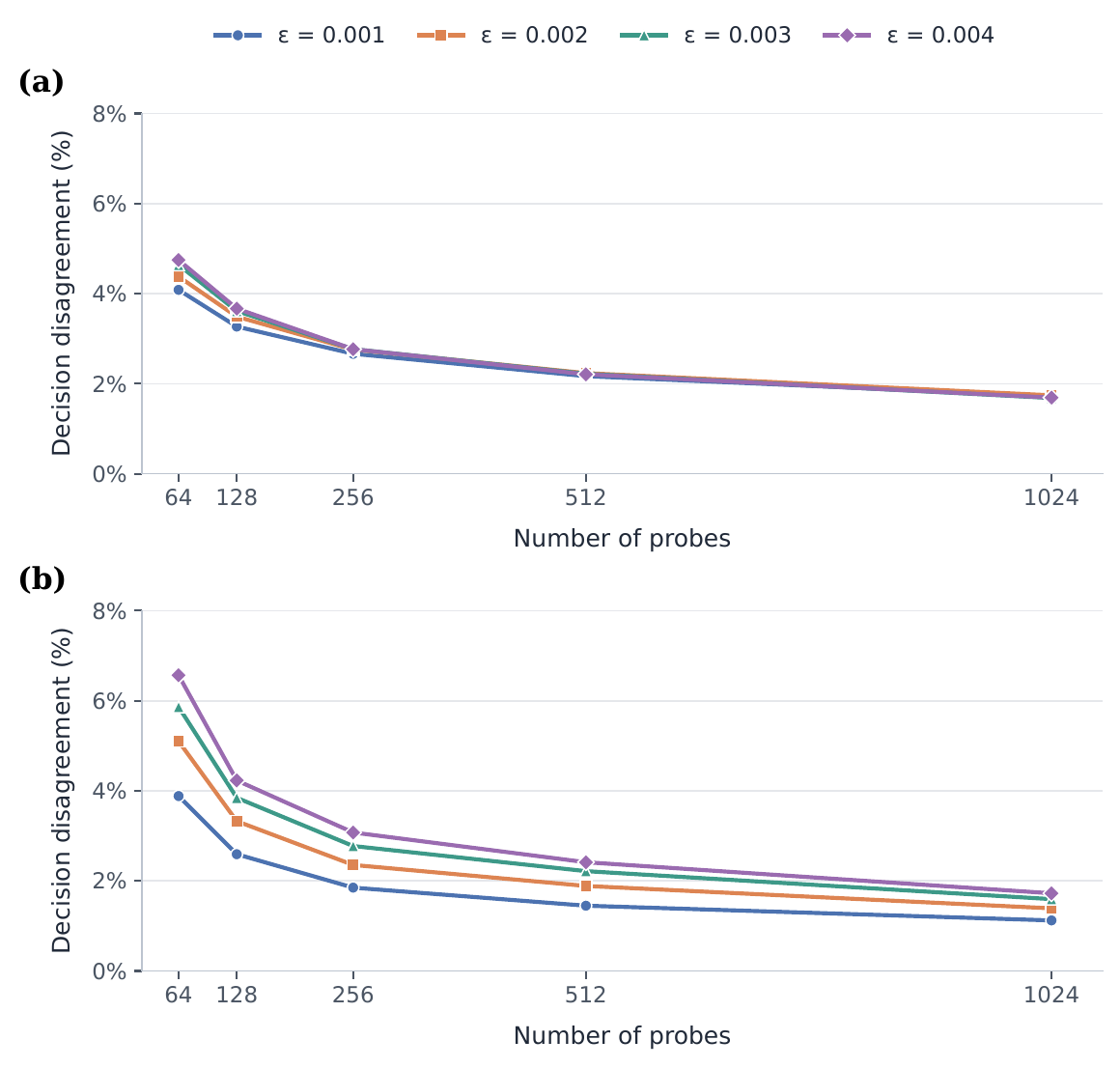}
  \caption{Refresh-decision disagreement across probe counts and refresh
  thresholds on (a) HunyuanVideo and (b) Wan2.1-14B-T2V,
  averaged over ten calibration prompts for each model.}
  \label{fig:probe-accuracy}
\end{figure}

On HunyuanVideo and Wan2.1-14B-T2V, we check the accuracy of the probe
estimate by deciding whether each cache has expired with both the probe
estimate in \cref{eq:probe-rse} and the full-query RSE in \cref{eq:rse},
and define decision disagreement as the fraction of decisions on which the
two differ. \Cref{fig:probe-accuracy} reports the disagreement under different
thresholds $\epsilon$ as the number of probes increases from 64 to 1024.
Disagreement decreases with more probes; with 512 probes, it is
2.17\%--2.24\% on HunyuanVideo and 1.45\%--2.41\% on Wan2.1 across
thresholds, and increasing to 1024 probes brings only a small further
reduction.

\subsection{Ablation Study}
\label{sec:ablation}

\paragraph{Component analysis.}
\Cref{tab:components} adds the two components of \method{} one at a time at
15\% density under the same refresh budget. Without Head-wise Refresh, all
heads are refreshed together at preset steps; without Residual Shrinking,
the plain residual is cached. Each component improves all fidelity metrics,
adding about 2~dB PSNR. 

\begin{figure}[!htb]
  \centering
  \includegraphics[width=\linewidth]{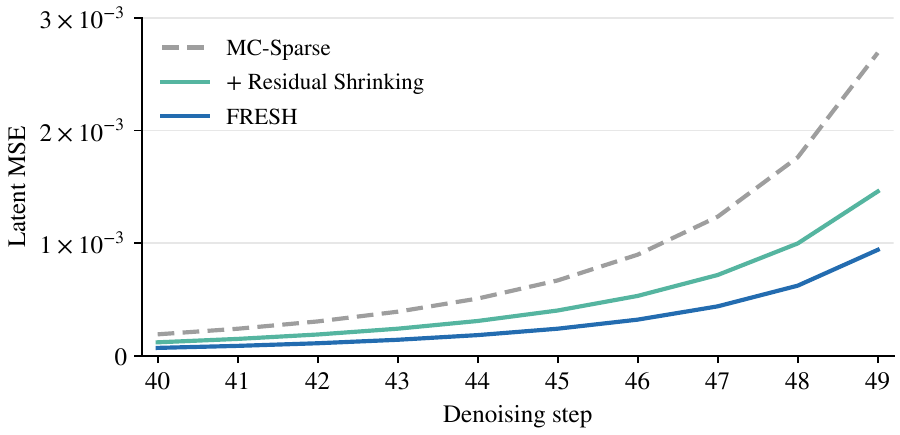}
  \caption{Latent MSE over the final ten denoising steps for the
  three configurations in \cref{tab:components}.}
  \label{fig:component-dynamics}
\end{figure}

We further visualize the per-step latent MSE of the three configurations
over the final ten denoising steps, measured against the latent obtained
with full attention throughout. As shown in \cref{fig:component-dynamics},
Residual Shrinking reduces the deviation, and adding
Head-wise Refresh reduces it further, with the ordering at every step
consistent with \cref{tab:components}.

\begin{table}[!htb]
  \centering
  \caption{Component analysis on HunyuanVideo at 15\% density.}
  \label{tab:components}
  \small
  \setlength{\tabcolsep}{4pt}
  \begin{tabular}{cc|ccc}
    \toprule
    \begin{tabular}{@{}c@{}}Residual\\Shrinking\end{tabular}
      & \begin{tabular}{@{}c@{}}Head-wise\\Refresh\end{tabular}
      & PSNR$\uparrow$ & SSIM$\uparrow$ & LPIPS$\downarrow$ \\
    \midrule
    -- & -- & 34.213 & 0.969 & 0.120 \\
    \checkmark & -- & 36.787 & 0.979 & 0.108 \\
    \rowcolor{oursbg}\checkmark & \checkmark & 38.827 & 0.985 & 0.103 \\
    \bottomrule
  \end{tabular}
\end{table}

\paragraph{Refresh schedules.}
Head-wise Refresh makes refresh decisions online and for each head.
\Cref{tab:schedules} ablates these two factors one at a time under the same
budget, with Residual Shrinking enabled. Let $\mathcal U_{t,\ell}$ be the
heads refreshed at layer $\ell$ and step $t$.

Online layer-level refresh keeps online decisions but refreshes the whole
layer once any head's cache expires,
\begin{equation}
  \mathcal U_{t,\ell}=
  \begin{cases}
    \{1,\dots,H\}, & \exists h: \widehat e_{t,h}>\epsilon,\\
    \emptyset, & \text{otherwise},
  \end{cases}
\end{equation}
where $H$ is the number of heads per layer.

Offline head-level refresh keeps head-level decisions but fixes one schedule
for all prompts by voting on the calibration prompts,
\begin{equation}
  \mathcal U_{t,\ell}=\{h:(t,\ell,h)\in\mathrm{Top}_B\,N\}.
\end{equation}
where $N(t,\ell,h)=\sum_{i=1}^{10}r_i(t,\ell,h)$ is the vote count for
refresh position $(t,\ell,h)$, and $r_i(t,\ell,h)\in\{0,1\}$ records whether
Head-wise Refresh refreshes at this position on calibration prompt $i$.
The operator $\mathrm{Top}_B\,N$ selects the $B$ refresh positions with the
largest vote counts, where $B$ is the total refresh budget.

Both variants improve over fixed-step refresh but fall below Head-wise
Refresh. With online decisions, head-level granularity improves PSNR by
0.33~dB over layer-level refresh, since heads in the same layer expire at
different steps (Obs.~1). With head-level granularity, online decisions
improve PSNR by 0.85~dB over offline scheduling, since the same head expires
at different steps across prompts (Obs.~2). Head-wise Refresh combines both
factors and achieves the best fidelity.

\begin{table}[!htb]
  \centering
  \caption{Ablation of refresh schedules on HunyuanVideo.}
  \label{tab:schedules}
  \small
  \setlength{\tabcolsep}{1.48pt}
  \begin{tabular}{@{}lcc|ccc@{}}
    \toprule
    Schedule & Online & \begin{tabular}{@{}c@{}}Head-\\level\end{tabular}
      & PSNR$\uparrow$ & SSIM$\uparrow$ & LPIPS$\downarrow$ \\
    \midrule
    Fixed-step & -- & -- & 36.787 & 0.979 & 0.108 \\
    Online layer-level & \checkmark & -- & 38.496 & 0.984 & 0.105 \\
    Offline head-level & -- & \checkmark & 37.982 & 0.983 & 0.106 \\
    \rowcolor{oursbg}Head-wise Refresh (Ours) & \checkmark & \checkmark & 38.827 & 0.985 & 0.103 \\
    \bottomrule
  \end{tabular}
\end{table}

\subsection{Efficiency}
\label{sec:efficiency}

\begin{figure}[!htb]
  \centering
  \includegraphics[width=\linewidth]{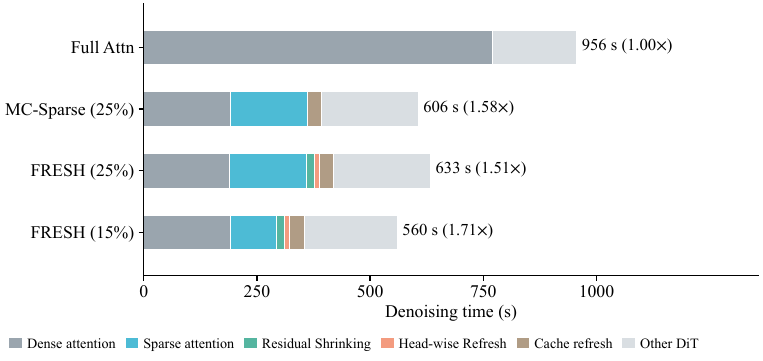}
  \caption{Denoising time breakdown of one complete inference run on
  HunyuanVideo at 720p.}
  \label{fig:runtime}
\end{figure}

\Cref{fig:runtime} breaks down the denoising time of one complete inference
run on HunyuanVideo. Head-wise Refresh evaluates the probe queries and takes
about 2\% of the total time, and Residual Shrinking, which clusters the keys
and forms the mean compensation term, takes about 3\%. The full attention
evaluated at refreshes is counted as cache refresh. To isolate the cost of
the two components, we also run \method{} at the same 25\% density as
MC-Sparse with the same number of refreshes. \method{} takes about 27~s longer,
which is the overhead of the two components. Since \method{} tracks full
attention more closely, it can run at 15\% density while still achieving
higher fidelity than MC-Sparse at 25\% (\cref{tab:main}). The sparse attention
time saved by this lower density far exceeds the component overhead, so the
total denoising time of \method{} is 7.6\% below that of MC-Sparse, raising
the speedup from 1.58$\times$ to 1.71$\times$.

\section{Conclusion}
\label{sec:conclusion}

We presented \method{}, which improves residual reuse along two complementary
dimensions by adaptively allocating a limited refresh budget and shrinking the
residual to be reused. Our observations show that refresh requirements vary
across heads and prompts, while shrinking the cached residual reduces reuse
error. Guided by these observations, \method{} combines
Head-wise Refresh for online refresh-budget allocation with Residual
Shrinking for caching a smaller residual. Experiments on Wan2.1,
HunyuanVideo, and MiniMax-H3 demonstrate improved fidelity to full attention
alongside faster DiT denoising. These results show that accurate residual reuse
is a promising direction for tracking full attention in sparse diffusion
transformers.

\par
\noindent\begin{minipage}{\linewidth}
\section*{LLM Usage Statement}

ChatGPT assisted with language polishing, reference checks, and revisions to code written by the authors. The authors independently developed the research ideas, designed the experiments, performed the theoretical derivations, and made all scientific contributions, without LLM input into ideas or hypotheses. They take full responsibility for the accuracy, originality, and entirety of the manuscript.
\end{minipage}
\par

\bibliographystyle{plainnat}
\bibliography{references}

\begin{thebibliography}{44}
\providecommand{\natexlab}[1]{#1}
\providecommand{\url}[1]{\texttt{#1}}
\expandafter\ifx\csname urlstyle\endcsname\relax
  \providecommand{\doi}[1]{doi: #1}\else
  \providecommand{\doi}{doi: \begingroup \urlstyle{rm}\Url}\fi

\bibitem[Bu et~al.(2026)Bu, Ling, Zhou, Wang, Zang, Lin, and
  Wang]{bu2025dicache}
Jiazi Bu, Pengyang Ling, Yujie Zhou, Yibin Wang, Yuhang Zang, Dahua Lin, and
  Jiaqi Wang.
\newblock Dicache: Let diffusion model determine its own cache.
\newblock In \emph{The Fourteenth International Conference on Learning
  Representations}, 2026.
\newblock URL \url{https://openreview.net/forum?id=kflYZjGumW}.

\bibitem[Chen et~al.(2026{\natexlab{a}})Chen, Liu, Huang, Lian, Yao, Lan, Lin,
  Ma, and Zhou]{chen2025rainfusion2}
Aiyue Chen, Yaofu Liu, Junjian Huang, Guang Lian, Yiwu Yao, Wangli Lan, Jing
  Lin, Zhixin Ma, and Tingting Zhou.
\newblock Rainfusion2.0: Temporal-spatial awareness and hardware-efficient
  block-wise sparse attention, 2026{\natexlab{a}}.
\newblock URL \url{https://arxiv.org/abs/2512.24086}.

\bibitem[Chen et~al.(2026{\natexlab{b}})Chen, Lai, Wang, Ouyang, Huang, Yue,
  Lu, and Guo]{chen2026mcsparse}
Jiarui Chen, Zeqiang Lai, Jiangshan Wang, Ziheng Ouyang, Ye~Huang, Xiangyu Yue,
  Cewu Lu, and Chunchao Guo.
\newblock Mc-sparse: Deconstructing and closing the dense-sparse attention gap
  in diffusion transformers, 2026{\natexlab{b}}.
\newblock URL \url{https://arxiv.org/abs/2610.06801}.

\bibitem[Chung et~al.(2026)Chung, Hyun, Lee, Han, Cha, Wee, Hong, and
  Heo]{liu2026seacache}
Jiwoo Chung, Sangeek Hyun, MinKyu Lee, Byeongju Han, Geonho Cha, Dongyoon Wee,
  Youngjun Hong, and Jae-Pil Heo.
\newblock Seacache: Spectral-evolution-aware cache for accelerating diffusion
  models.
\newblock In \emph{Proceedings of the IEEE/CVF Conference on Computer Vision
  and Pattern Recognition (CVPR)}, pages 14283--14294, June 2026.

\bibitem[Gao et~al.(2025)Gao, Chen, Shi, Tan, Liu, Zhao, Wang, and
  Lian]{gao2025lemica}
Huanlin Gao, Ping Chen, Fuyuan Shi, Chao Tan, Zhaoxiang Liu, Fang Zhao, Kai
  Wang, and Shiguo Lian.
\newblock Lemica: Lexicographic minimax path caching for efficient
  diffusion-based video generation.
\newblock In \emph{The Thirty-ninth Annual Conference on Neural Information
  Processing Systems}, 2025.
\newblock URL \url{https://openreview.net/forum?id=QIXdI207nq}.

\bibitem[Huang et~al.(2024)Huang, He, Yu, Zhang, Si, Jiang, Zhang, Wu, Jin,
  Chanpaisit, Wang, Chen, Wang, Lin, Qiao, and Liu]{huang2024vbench}
Ziqi Huang, Yinan He, Jiashuo Yu, Fan Zhang, Chenyang Si, Yuming Jiang, Yuanhan
  Zhang, Tianxing Wu, Qingyang Jin, Nattapol Chanpaisit, Yaohui Wang, Xinyuan
  Chen, Limin Wang, Dahua Lin, Yu~Qiao, and Ziwei Liu.
\newblock Vbench: Comprehensive benchmark suite for video generative models.
\newblock In \emph{Proceedings of the IEEE/CVF Conference on Computer Vision
  and Pattern Recognition (CVPR)}, pages 21807--21818, June 2024.

\bibitem[Kahatapitiya et~al.(2025)Kahatapitiya, Liu, He, Liu, Jia, Zhang, Ryoo,
  and Xie]{kahatapitiya2025adacache}
Kumara Kahatapitiya, Haozhe Liu, Sen He, Ding Liu, Menglin Jia, Chenyang Zhang,
  Michael~S. Ryoo, and Tian Xie.
\newblock Adaptive caching for faster video generation with diffusion
  transformers.
\newblock In \emph{Proceedings of the IEEE/CVF International Conference on
  Computer Vision (ICCV)}, pages 15240--15252, October 2025.

\bibitem[Kong et~al.(2024)Kong, Tian, Zhang, Min, Dai, Zhou, Xiong, Li, Wu,
  Zhang, Wu, Lin, Wang, Wang, Li, Huang, et~al.]{kong2025hunyuanvideo}
Weijie Kong, Qi~Tian, Zijian Zhang, Rox Min, Zuozhuo Dai, Jin Zhou, Jiangfeng
  Xiong, Xin Li, Bo~Wu, Jianwei Zhang, Kathrina Wu, Qin Lin, Aladdin Wang,
  Andong Wang, Changlin Li, Duojun Huang, et~al.
\newblock Hunyuanvideo: A systematic framework for large video generative
  models, 2024.
\newblock URL \url{https://arxiv.org/abs/2412.03603}.

\bibitem[Li et~al.(2026{\natexlab{a}})Li, Li, Chen, Ye, Liu, Yu, Wang, Zhang,
  Xie, Xie, and Han]{li2026solattn}
Haopeng Li, Yitong Li, Junsong Chen, Tian Ye, Haozhe Liu, Jincheng Yu, Duomin
  Wang, Ruihua Zhang, Zeke Xie, Enze Xie, and Song Han.
\newblock Sol-attn: Accelerating video generation inference via on-the-fly
  attention sparsification, 2026{\natexlab{a}}.
\newblock URL \url{https://arxiv.org/abs/2607.24027}.

\bibitem[Li et~al.(2026{\natexlab{b}})Li, Shao, Zhong, Zhou, Bai, Xiong, and
  Xie]{li2026pisa}
Haopeng Li, Shitong Shao, Wenliang Zhong, Zikai Zhou, Lichen Bai, Hui Xiong,
  and Zeke Xie.
\newblock Pisa: Piecewise sparse attention is wiser for efficient diffusion
  transformers, 2026{\natexlab{b}}.
\newblock URL \url{https://arxiv.org/abs/2602.01077}.

\bibitem[Li et~al.(2025)Li, Li, Cai, Xi, Yang, Lin, Zhang, Yang, Hu, Peng,
  Agrawala, Stoica, Keutzer, and Han]{li2025radial}
Xingyang Li, Muyang Li, Tianle Cai, Haocheng Xi, Shuo Yang, Yujun Lin, Lvmin
  Zhang, Songlin Yang, Jinbo Hu, Kelly Peng, Maneesh Agrawala, Ion Stoica, Kurt
  Keutzer, and Song Han.
\newblock Radial attention: $\mathcal{O}(n\log n)$ sparse attention with energy
  decay for long video generation.
\newblock In \emph{The Thirty-ninth Annual Conference on Neural Information
  Processing Systems}, 2025.
\newblock URL \url{https://openreview.net/forum?id=hYovE4nHTt}.

\bibitem[Liang et~al.(2026)Liang, Chen, Hou, Fan, Wu, Tao, and
  Wang]{liang2026vmonarch}
Cheng Liang, Haoxian Chen, Liang Hou, Qi~Fan, Gangshan Wu, Xin Tao, and Limin
  Wang.
\newblock Vmonarch: Efficient video diffusion transformers with structured
  attention.
\newblock In \emph{Proceedings of the IEEE/CVF Conference on Computer Vision
  and Pattern Recognition (CVPR)}, pages 4613--4623, June 2026.

\bibitem[Liu et~al.(2025{\natexlab{a}})Liu, Zhang, Wang, Wei, Qiu, Zhao, Zhang,
  Ye, and Wan]{liu2025teacache}
Feng Liu, Shiwei Zhang, Xiaofeng Wang, Yujie Wei, Haonan Qiu, Yuzhong Zhao,
  Yingya Zhang, Qixiang Ye, and Fang Wan.
\newblock Timestep embedding tells: It's time to cache for video diffusion
  model.
\newblock In \emph{Proceedings of the IEEE/CVF Conference on Computer Vision
  and Pattern Recognition (CVPR)}, pages 7353--7363, June 2025{\natexlab{a}}.

\bibitem[Liu et~al.(2025{\natexlab{b}})Liu, Zou, Lyu, Chen, and
  Zhang]{liu2025taylorseer}
Jiacheng Liu, Chang Zou, Yuanhuiyi Lyu, Junjie Chen, and Linfeng Zhang.
\newblock From reusing to forecasting: Accelerating diffusion models with
  taylorseers.
\newblock In \emph{Proceedings of the IEEE/CVF International Conference on
  Computer Vision (ICCV)}, pages 15853--15863, October 2025{\natexlab{b}}.

\bibitem[Liu et~al.(2026)Liu, Hu, Zhang, Jiang, and Yuan]{liu2026moddit}
Yuxi Liu, Yipeng Hu, Zekun Zhang, Kunze Jiang, and Kun Yuan.
\newblock Mixture of distributions matters: Dynamic sparse attention for
  efficient video diffusion transformers.
\newblock In \emph{Forty-third International Conference on Machine Learning},
  2026.
\newblock URL \url{https://openreview.net/forum?id=D8ETPuIu7Q}.

\bibitem[Luo et~al.(2026)Luo, Chen, Wang, Wang, Zhu, Sun, Gao, Chen, and
  Li]{luo2026svoo}
Jiayi Luo, Jiayu Chen, Jiankun Wang, Cong Wang, Hanxin Zhu, Qingyun Sun, Chen
  Gao, Zhibo Chen, and Jianxin Li.
\newblock Attention sparsity is input-stable: Training-free sparse attention
  for video generation via offline sparsity profiling and online {QK}
  co-clustering.
\newblock In \emph{Forty-third International Conference on Machine Learning},
  2026.
\newblock URL \url{https://openreview.net/forum?id=lACOz6QXrK}.

\bibitem[Lv et~al.(2025)Lv, Si, Song, Yang, Qiao, Liu, and
  Wong]{lv2024fastercache}
Zhengyao Lv, Chenyang Si, Junhao Song, Zhenyu Yang, Yu~Qiao, Ziwei Liu, and
  Kwan-Yee~K. Wong.
\newblock Fastercache: Training-free video diffusion model acceleration with
  high quality.
\newblock In \emph{The Thirteenth International Conference on Learning
  Representations}, 2025.
\newblock URL \url{https://openreview.net/forum?id=W49UjcpGxx}.

\bibitem[Lv et~al.(2026)Lv, Zhu, Wang, Tian, Zhang, Chen, Zang, Zhao, and
  Wu]{navicache2026}
Zheqi Lv, Zhibo Zhu, Jinke Wang, Qi~Tian, Shengyu Zhang, Zhengyu Chen, Chengxi
  Zang, Zhou Zhao, and Fei Wu.
\newblock Navicache: Test-time self-calibration caching for video generation.
\newblock In \emph{Forty-third International Conference on Machine Learning},
  2026.
\newblock URL \url{https://openreview.net/forum?id=SFiwuSvDhs}.

\bibitem[Ma et~al.(2024)Ma, Fang, and Wang]{ma2024deepcache}
Xinyin Ma, Gongfan Fang, and Xinchao Wang.
\newblock Deepcache: Accelerating diffusion models for free.
\newblock In \emph{Proceedings of the IEEE/CVF Conference on Computer Vision
  and Pattern Recognition (CVPR)}, pages 15762--15772, June 2024.

\bibitem[Ma et~al.(2025)Ma, Wei, Wang, Zhang, and Tian]{ma2025magcache}
Zehong Ma, Longhui Wei, Feng Wang, Shiliang Zhang, and Qi~Tian.
\newblock Magcache: Fast video generation with magnitude-aware cache.
\newblock In \emph{The Thirty-ninth Annual Conference on Neural Information
  Processing Systems}, 2025.
\newblock URL \url{https://openreview.net/forum?id=KZn7TDOL4J}.

\bibitem[{MiniMax}(2026)]{minimax2026h3}
{MiniMax}.
\newblock {MiniMax H3: An Open Model Breaking the Boundaries Between Tasks and
  Modalities}.
\newblock Official research blog, 2026.
\newblock URL \url{https://www.minimax.io/blog/minimax-h3}.
\newblock Accessed 2026-11-10.

\bibitem[Peebles and Xie(2023)]{peebles2023dit}
William Peebles and Saining Xie.
\newblock Scalable diffusion models with transformers.
\newblock In \emph{Proceedings of the IEEE/CVF International Conference on
  Computer Vision (ICCV)}, pages 4195--4205, October 2023.

\bibitem[Shah et~al.(2024)Shah, Bikshandi, Zhang, Thakkar, Ramani, and
  Dao]{shah2024flashattention3}
Jay Shah, Ganesh Bikshandi, Ying Zhang, Vijay Thakkar, Pradeep Ramani, and Tri
  Dao.
\newblock Flashattention-3: Fast and accurate attention with asynchrony and
  low-precision.
\newblock In \emph{The Thirty-eighth Annual Conference on Neural Information
  Processing Systems}, 2024.
\newblock URL \url{https://openreview.net/forum?id=tVConYid20}.

\bibitem[Tan et~al.(2026)Tan, Wang, Qiao, Zhang, Bai, Gong, Jin, and
  Li]{tan2026adacluster}
Haoyue Tan, Shengnan Wang, Yulin Qiao, Juncheng Zhang, Youhui Bai, Ping Gong,
  Zewen Jin, and Cheng Li.
\newblock Adacluster: Adaptive query-key clustering for sparse attention in
  video generation.
\newblock In \emph{Proceedings of the IEEE/CVF Conference on Computer Vision
  and Pattern Recognition (CVPR)}, pages 43249--43259, June 2026.

\bibitem[Team(2025)]{wan2025wan}
Wan Team.
\newblock Wan: Open and advanced large-scale video generative models.
\newblock 2025.

\bibitem[Wang et~al.(2026{\natexlab{a}})Wang, Lai, Chen, Guo, Guo, Li, Yue, and
  Guo]{wang2026elasticdit}
Jiangshan Wang, Zeqiang Lai, Jiarui Chen, Jiayi Guo, Hang Guo, Xiu Li, Xiangyu
  Yue, and Chunchao Guo.
\newblock Elastic diffusion transformer.
\newblock In \emph{Forty-third International Conference on Machine Learning},
  2026{\natexlab{a}}.
\newblock URL \url{https://openreview.net/forum?id=493YXJPdeq}.

\bibitem[Wang et~al.(2026{\natexlab{b}})Wang, Zhao, Guo, Wang, Guo, Zhu, Li,
  and Yue]{wang2026precisecache}
Jiangshan Wang, Kang Zhao, Jiayi Guo, Jiayu Wang, Hang Guo, Chenyang Zhu, Xiu
  Li, and Xiangyu Yue.
\newblock Precisecache: Precise feature caching for efficient and high-fidelity
  video generation.
\newblock In \emph{The Fourteenth International Conference on Learning
  Representations}, 2026{\natexlab{b}}.
\newblock URL \url{https://openreview.net/forum?id=DjfRkr82jn}.

\bibitem[Wu et~al.(2026)Wu, Hou, Yang, Tian, Wan, ZHANG, and Tong]{wu2025vmoba}
Jianzong Wu, Liang Hou, Haotian Yang, Ye~Tian, Pengfei Wan, Di~ZHANG, and
  Yunhai Tong.
\newblock {VM}o{BA}: Mixture-of-block attention for video diffusion models.
\newblock In \emph{The Fourteenth International Conference on Learning
  Representations}, 2026.
\newblock URL \url{https://openreview.net/forum?id=oQaRElUdmh}.

\bibitem[Xi et~al.(2025)Xi, Yang, Zhao, Xu, Li, Li, Lin, Cai, Zhang, Li, Chen,
  Stoica, Keutzer, and Han]{xi2025svg}
Haocheng Xi, Shuo Yang, Yilong Zhao, Chenfeng Xu, Muyang Li, Xiuyu Li, Yujun
  Lin, Han Cai, Jintao Zhang, Dacheng Li, Jianfei Chen, Ion Stoica, Kurt
  Keutzer, and Song Han.
\newblock Sparse video-gen: Accelerating video diffusion transformers with
  spatial-temporal sparsity.
\newblock In \emph{Forty-second International Conference on Machine Learning},
  2025.
\newblock URL \url{https://openreview.net/forum?id=u8CA3qIS0V}.

\bibitem[Xia et~al.(2025)Xia, Ling, Fu, Wang, Li, Xiao, and Cui]{xia2025adaspa}
Yifei Xia, Suhan Ling, Fangcheng Fu, Yujie Wang, Huixia Li, Xuefeng Xiao, and
  Bin Cui.
\newblock Training-free and adaptive sparse attention for efficient long video
  generation.
\newblock In \emph{Proceedings of the IEEE/CVF International Conference on
  Computer Vision (ICCV)}, pages 15982--15993, October 2025.

\bibitem[Xu et~al.(2025)Xu, Xiao, Huang, Guo, and Han]{xu2025xattention}
Ruyi Xu, Guangxuan Xiao, Haofeng Huang, Junxian Guo, and Song Han.
\newblock {XA}ttention: Block sparse attention with antidiagonal scoring.
\newblock In \emph{Forty-second International Conference on Machine Learning},
  2025.
\newblock URL \url{https://openreview.net/forum?id=KG6aBfGi6e}.

\bibitem[Yang et~al.(2025)Yang, Xi, Zhao, Li, Zhang, Cai, Lin, Li, Xu, Peng,
  Chen, Han, Keutzer, and Stoica]{yang2026svg2}
Shuo Yang, Haocheng Xi, Yilong Zhao, Muyang Li, Jintao Zhang, Han Cai, Yujun
  Lin, Xiuyu Li, Chenfeng Xu, Kelly Peng, Jianfei Chen, Song Han, Kurt Keutzer,
  and Ion Stoica.
\newblock Sparse videogen2: Accelerate video generation with sparse attention
  via semantic-aware permutation.
\newblock In \emph{The Thirty-ninth Annual Conference on Neural Information
  Processing Systems}, 2025.
\newblock URL \url{https://openreview.net/forum?id=WPU17d1l7R}.

\bibitem[Yuan et~al.(2024)Yuan, Zhang, Pu, Ning, Zhang, Zhao, Yan, Dai, and
  Wang]{yuan2024ditfastattn}
Zhihang Yuan, Hanling Zhang, Lu~Pu, Xuefei Ning, Linfeng Zhang, Tianchen Zhao,
  Shengen Yan, Guohao Dai, and Yu~Wang.
\newblock Di{TF}astattn: Attention compression for diffusion transformer
  models.
\newblock In \emph{The Thirty-eighth Annual Conference on Neural Information
  Processing Systems}, 2024.
\newblock URL \url{https://openreview.net/forum?id=51HQpkQy3t}.

\bibitem[Zhang et~al.(2025{\natexlab{a}})Zhang, Su, Yuan, Chen, Shen, Fan, Yan,
  Dai, and Wang]{zhang2025ditfastattnv2}
Hanling Zhang, Rundong Su, Zhihang Yuan, Pengtao Chen, Mingzhu Shen, Yibo Fan,
  Shengen Yan, Guohao Dai, and Yu~Wang.
\newblock Ditfastattnv2: Head-wise attention compression for multi-modality
  diffusion transformers.
\newblock In \emph{Proceedings of the IEEE/CVF International Conference on
  Computer Vision (ICCV)}, pages 16399--16409, October 2025{\natexlab{a}}.

\bibitem[Zhang et~al.(2025{\natexlab{b}})Zhang, Xiang, Huang, wei, Xi, Zhu, and
  Chen]{zhang2025spargeattn}
Jintao Zhang, Chendong Xiang, Haofeng Huang, Jia wei, Haocheng Xi, Jun Zhu, and
  Jianfei Chen.
\newblock Spargeattention: Accurate and training-free sparse attention
  accelerating any model inference.
\newblock In \emph{Forty-second International Conference on Machine Learning},
  2025{\natexlab{b}}.
\newblock URL \url{https://openreview.net/forum?id=74c3Wwk8Tc}.

\bibitem[Zhang et~al.(2026{\natexlab{a}})Zhang, Jiang, Xiang, Feng, Hu, Xi,
  Chen, and Zhu]{zhang2026spargeattn2}
Jintao Zhang, Kai Jiang, Chendong Xiang, Weiqi Feng, Yuezhou Hu, Haocheng Xi,
  Jianfei Chen, and Jun Zhu.
\newblock Spargeattention2: Trainable sparse attention via hybrid top-k+top-p
  masking and distillation fine-tuning, 2026{\natexlab{a}}.
\newblock URL \url{https://arxiv.org/abs/2602.13515}.

\bibitem[Zhang et~al.(2026{\natexlab{b}})Zhang, Wang, Jiang, Yang, Zheng, Xi,
  Wang, Zhu, Zhao, Stoica, Gonzalez, Chen, and Zhu]{zhang2025sla}
Jintao Zhang, Haoxu Wang, Kai Jiang, Shuo Yang, Kaiwen Zheng, Haocheng Xi,
  Ziteng Wang, Hongzhou Zhu, Min Zhao, Ion Stoica, Joseph~E. Gonzalez, Jianfei
  Chen, and Jun Zhu.
\newblock {SLA}: Beyond sparsity in diffusion transformers via fine-tunable
  sparse{\textendash}linear attention.
\newblock In \emph{The Fourteenth International Conference on Learning
  Representations}, 2026{\natexlab{b}}.
\newblock URL \url{https://openreview.net/forum?id=eD8IPvNoZB}.

\bibitem[Zhang et~al.(2026{\natexlab{c}})Zhang, Wang, Jiang, Zheng, Jiang,
  Stoica, Chen, Zhu, and Gonzalez]{zhang2026sla2}
Jintao Zhang, Haoxu Wang, Kai Jiang, Kaiwen Zheng, Youhe Jiang, Ion Stoica,
  Jianfei Chen, Jun Zhu, and Joseph~E. Gonzalez.
\newblock Sla2: Sparse-linear attention with learnable routing and
  quantization-aware training, 2026{\natexlab{c}}.
\newblock URL \url{https://arxiv.org/abs/2602.12675}.

\bibitem[Zhang et~al.(2025{\natexlab{c}})Zhang, Chen, Huang, Lin, Liu, Stoica,
  Xing, and Zhang]{zhang2025vsa}
Peiyuan Zhang, Yongqi Chen, Haofeng Huang, Will Lin, Zhengzhong Liu, Ion
  Stoica, Eric~P. Xing, and Hao Zhang.
\newblock Faster video diffusion with trainable sparse attention.
\newblock In \emph{The Thirty-ninth Annual Conference on Neural Information
  Processing Systems}, 2025{\natexlab{c}}.
\newblock URL \url{https://openreview.net/forum?id=VrYCLQ5inI}.

\bibitem[Zhang et~al.(2025{\natexlab{d}})Zhang, Chen, Su, Ding, Stoica, Liu,
  and Zhang]{zhang2025sta}
Peiyuan Zhang, Yongqi Chen, Runlong Su, Hangliang Ding, Ion Stoica, Zhengzhong
  Liu, and Hao Zhang.
\newblock Fast video generation with sliding tile attention.
\newblock In \emph{Forty-second International Conference on Machine Learning},
  2025{\natexlab{d}}.
\newblock URL \url{https://openreview.net/forum?id=U74MOXPEJd}.

\bibitem[Zhang et~al.(2018)Zhang, Isola, Efros, Shechtman, and
  Wang]{zhang2018lpips}
Richard Zhang, Phillip Isola, Alexei~A. Efros, Eli Shechtman, and Oliver Wang.
\newblock The unreasonable effectiveness of deep features as a perceptual
  metric.
\newblock In \emph{Proceedings of the IEEE Conference on Computer Vision and
  Pattern Recognition (CVPR)}, June 2018.

\bibitem[Zhou et~al.(2025)Zhou, Liang, Chen, Feng, Chen, Lin, Ding, Tan, Zhao,
  and Bai]{zhou2025easycache}
Xin Zhou, Dingkang Liang, Kaijin Chen, Tianrui Feng, Xiwu Chen, Hongkai Lin,
  Yikang Ding, Feiyang Tan, Hengshuang Zhao, and Xiang Bai.
\newblock Less is enough: Training-free video diffusion acceleration via
  runtime-adaptive caching, 2025.
\newblock URL \url{https://arxiv.org/abs/2507.02860}.

\bibitem[Zhou et~al.(2026)Zhou, Mang, Yang, Xi, Zhang, Mao, Gonzalez, Keutzer,
  Stoica, and Cheung]{zhou2026svgear}
Xuanyi Zhou, Qiuyang Mang, Shuo Yang, Haocheng Xi, Jintao Zhang, Huanzhi Mao,
  Joseph~E. Gonzalez, Kurt Keutzer, Ion Stoica, and Alvin Cheung.
\newblock Svg-ear: Parameter-free linear compensation for sparse video
  generation via error-aware routing.
\newblock In \emph{ECCV (50)}, pages 167--185, 2026.
\newblock URL \url{https://doi.org/10.1007/978-3-032-37359-5_10}.

\bibitem[Zou et~al.(2025)Zou, Liu, Liu, Huang, and Zhang]{zou2025toca}
Chang Zou, Xuyang Liu, Ting Liu, Siteng Huang, and Linfeng Zhang.
\newblock Accelerating diffusion transformers with token-wise feature caching.
\newblock In \emph{The Thirteenth International Conference on Learning
  Representations}, 2025.
\newblock URL \url{https://openreview.net/forum?id=yYZbZGo4ei}.

\end{thebibliography}
\end{document}